%% file: main.tex
\documentclass[10pt,twocolumn,letterpaper]{article}

\usepackage[pagenumbers]{cvpr} 

\usepackage{multirow}
\usepackage{cuted}
\usepackage{currfile}

\definecolor{cvprblue}{rgb}{0.21,0.49,0.74}
\usepackage[pagebackref,breaklinks,colorlinks,allcolors=cvprblue]{hyperref}

\def\confName{CVPR}
\def\confYear{2027}

\def\ModelName{BEVVoting}

\title{\ModelName: Multi-View Voting for Weakly Supervised 3D Pedestrian Detection}

\author{Rasho Ali \quad Max Mehltretter \quad Christian Heipke\\
Institute of Photogrammetry and GeoInformation\\
Leibniz University Hannover\\
{\tt\small \{ali,mehltretter,heipke\}@ipi.uni-hannover.de}
}

\begin{document}
\maketitle
\input{fig/teaser}
\input{sec/0_abstract}    
\input{sec/1_intro}
\input{sec/2_related_work}
\input{sec/3_method}
\input{sec/4_experiments}
\input{sec/5_results}

\section*{LLM Usage Statement}
We employed a large language model (OpenAI's ChatGPT) for polishing the language, improving the clarity of expression, and assisting with code refinement. All suggested code modifications were reviewed and validated by the authors. The model was not involved in the conception or design of the research, the development of the proposed methods, the execution of experiments, data analysis, or the interpretation of results and derivation of conclusions. The authors take full responsibility for all scientific contributions of this work.

{
    \small
    \bibliographystyle{ieeenat_fullname}
    \bibliography{main}
}

\input{sec/X_suppl}

\end{document}

%% file: fig/teaser.tex
\begin{strip}
\centering
\includegraphics[width=0.95\linewidth]{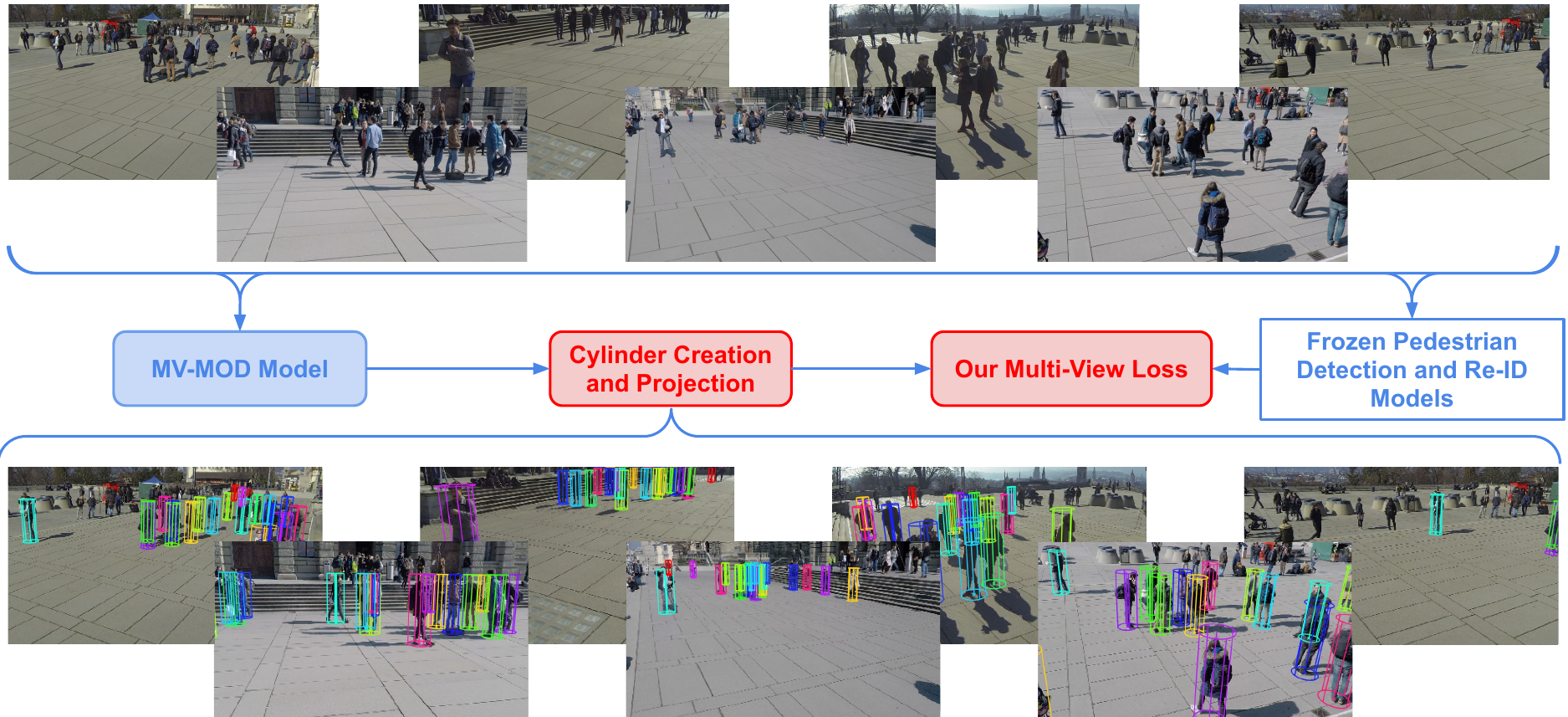}
\captionof{figure}{\textbf{\ModelName} Overview of the proposed weakly supervised multi-view multi-object-detection (MV-MOD) framework. Given synchronized images from multiple cameras (top row), an MV-MOD network predicts pedestrians as 3D cylinders in the bird's-eye view (BEV), estimating their center positions, heights, radii, and center offsets. The predicted cylinders are then projected into the individual camera views (bottom row). These projections are compared with automatically generated 2D pedestrian detections using our visibility-aware geometric matching strategy. The resulting multi-view loss accounts for occlusions and missing detections across cameras, providing supervision for the MV-MOD network without requiring any annotated BEV pedestrian positions.}
\captionsetup{hypcap=true}
\label{fig:\currfilebase}%
\end{strip}

%% file: sec/0_abstract.tex
\begin{abstract}
Multi-view pedestrian detection (MV-MOD) combines observations from multiple cameras to localize pedestrians in 3D, especially crowded scenes, where occlusions often limit single-view detection. Most existing methods rely on manually annotated pedestrian positions in the bird's-eye view (BEV) for training. Obtaining these annotations is labor-intensive and time-consuming, while large amounts of multi-camera video are available without labels. In this work, we introduce \ModelName\ a novel framework for training MV-MOD networks using automatically generated 2D pedestrian detections instead of BEV annotations. We represent pedestrians as 3D cylinders and project the predicted volumes into the camera images, where they are compared with 2D detections. A visibility-aware geometric matching procedure then associates these projections with the 2D detections across cameras, accounting for occlusions and detections missing in individual views. 
The resulting training objective can be applied to existing MV-MOD architectures, both for training without BEV annotations and for pretraining on unlabeled multi-camera video. Without requiring any BEV annotations, our method achieves state-of-the-art for weakly supervised and self-supervised methods on both WILDTRACK and MultiviewX, reaching 84.8\% and 81.6\% MODA, respectively. Furthermore, fine-tuning the pretrained model using only 10\% of the available BEV annotations achieves 89.8\% MODA, approaching the 91.0\% obtained when training from scratch on the fully annotated dataset. These results highlight the effectiveness of our approach in reducing annotation requirements while achieving performance close to fully supervised training.
\end{abstract}

%% file: sec/1_intro.tex
\section{Introduction}
\label{sec:intro}

Detecting pedestrians in crowded scenes is challenging due to frequent occlusions, particularly when relying on a single camera view. However, pedestrians occluded in one view may still be visible in another, allowing multi-view pedestrian detection to combine observations from multiple cameras to estimate pedestrian positions on a common ground plane, typically represented as a bird's-eye view (BEV). Most existing approaches rely on supervised training with manually annotated BEV positions, which requires identifying pedestrians across camera views and determining their positions on the ground plane, making the annotation process expensive and time-consuming.
The need for BEV annotations also limits the use of unlabeled multi-camera recordings. For example, WILDTRACK \cite{chavdarova2017wildtrack} provides approximately 35 minutes of synchronized videos from seven cameras, but only 400 timestamps, about 3.3 minutes, are annotated. Although 2D pedestrian detectors can be used to automatically generate observations for the remaining frames, these detections cannot directly serve as supervision for BEV-based networks, because they do not provide ground-plane positions or correspondences between camera views. In addition, detections may be missing due to occlusions or detector errors, particularly in crowded areas.

\begin{figure}[t]
  \centering
   \includegraphics[width=0.95\linewidth]{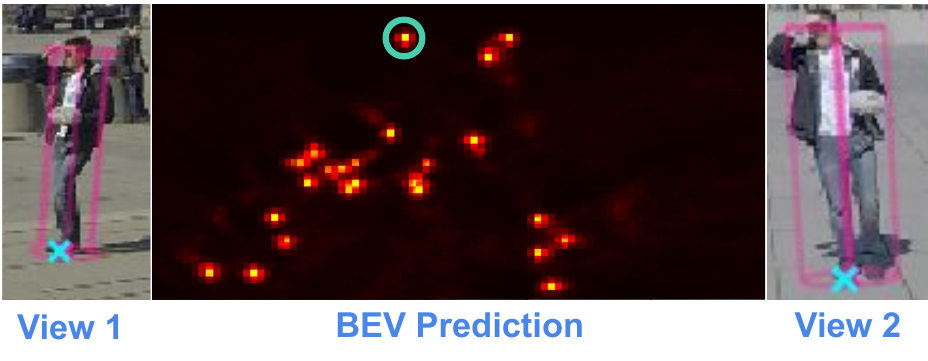}

   \caption{Cylinder-based pedestrian representation. A pedestrian detected in the BEV prediction (center) is represented by a 3D cylinder and projected into two different camera views (left and right).}
   \label{fig:cylinder_example}
\end{figure}

Existing methods also have investigated learning multi-view pedestrian detection without manually annotated BEV positions. However, these approaches often rely on specialized network architectures or the generation of BEV pseudo-labels, which remains challenging due to the scarcity of annotated multi-view multi-object detection datasets and the lack of reliable pretrained models. In contrast, 2D detectors benefit from large-scale annotated datasets, which allow to generate more reliable pseudo-labels. Building on this advantage, we aim to train conventional BEV-based MV-MOD networks directly from 2D pedestrian detections, without first converting them into BEV annotations.
To achieve this, we represent each pedestrian as a 3D cylinder located on the ground plane, estimate the associated parameters and use the camera intrinsics and extrinsics to project the cylinder into the individual camera views, where their projected bounding boxes are compared with automatically generated 2D detections, see Figure \ref{fig:cylinder_example}. Since pedestrians may overlap in an image and some predictions may not be visible in all cameras, we introduce a visibility-aware geometric matching strategy to associate the projected pedestrian hypotheses with 2D detections while accounting for occlusions and missing observations. As the BEV predictions are represented as 3D cylinders, the resulting correspondences provide direct supervision for their center positions, heights, radii and offsets.

Our framework requires only minor adaptations to the prediction head of the underlying MV-MOD architecture and supports both training without BEV annotations and pretraining on unlabeled multi-camera videos. Without requiring any BEV annotations, our approach achieves state-of-the-art performance on both WILDTRACK and MultiviewX, reaching 84.8\% and 81.6\% MODA, respectively. Furthermore, fine-tuning the pretrained model using only 10\% of the available BEV annotations achieves 89.8\% MODA, approaching the 91.0\% obtained when training from scratch on the fully annotated dataset. These results demonstrate the effectiveness of our approach in substantially reducing annotation requirements while achieving performance close to fully supervised training.

The main contributions of this work are:
\begin{itemize}
    \item A weakly supervised training strategy for existing BEV-based MV-MOD architectures that learns directly from automatically generated 2D pedestrian detections, without requiring manually annotated BEV positions or intermediate BEV pseudo-labels.
    \item A cylinder-based pedestrian representation combined with visibility-aware geometric matching to derive supervision from multiple camera views while accounting for occlusions, missing detections, and geometric ambiguities.
\end{itemize}

%% file: sec/2_related_work.tex
\section{Related Work}
\label{sec:related_work}

\subsection{Supervised Multi-View Pedestrian Detection}

Recent end-to-end multi-view pedestrian detection (MV-MOD) methods combine information from multiple cameras to detect pedestrians and perform spatial associations across views \citep{hou2020multiview_MVDet,hou2021multiview_MVDeTr,song2021_SHOT,qiu2022_3DROM,aung2024_3Dfeaturpooling,beyond_centers}. Most of these methods follow a similar processing pipeline, consisting of feature extraction, projection, cross-view aggregation, and pedestrian localization. First, image features are extracted independently from each camera view using a CNN backbone. These features are then projected into a common coordinate system, typically represented as a BEV grid. The projected features are subsequently aggregated across cameras, and a detection head predicts pedestrian positions on the ground plane.

MVDet \citep{hou2020multiview_MVDet} follows this approach by projecting image features onto a common ground plane using known intrinsics and extrinsics parameters. However, projecting features onto a single plane introduces distortions, particularly for image regions above the ground. To reduce these shortcomings, SHOT \citep{song2021_SHOT} employs stacked homographies at different height levels, while 3DROM \citep{qiu2022_3DROM} uses a 3D feature representation and introduces random occlusions during training to improve robustness. Other methods focus on improving the aggregation of features across cameras. MVDeTr \citep{hou2021multiview_MVDeTr} uses a transformer-based architecture to aggregate multi-view features, while Aung et al. \citep{aung2024_3Dfeaturpooling} introduce a 3D feature pulling strategy to reduce projection distortions. In addition to improving detection accuracy,
Ali et al. \citep{beyond_centers} address information loss during feature projection and cross-view aggregation by using a bounding-box voxel projection that aggregates image features within the projected voxel extent, instead of sampling only at the voxel center. Additionally, ReID-based similarity weighting is used to reduce the influence of inconsistent observations during cross-view aggregation. 
More recently, Phan et al. \citep{phan2026mvdgc} introduce MVDGC, which represents pedestrians as 3D cylindrical queries to jointly estimate BEV positions and 2D bounding boxes. The cylinders are projected into the camera views to extract image features and enforce geometric consistency between the BEV and image-space predictions. While MVDGC relies on supervised BEV localization, our method uses these correspondences to derive supervision directly from automatically generated 2D detections, without requiring BEV annotations.

Despite these improvements, most methods still rely on manually annotated BEV pedestrian positions for training.
This limitation is shared by the methods discussed above, which have introduced various improvements in feature projection, aggregation, and occlusion handling. A training strategy that can be applied to existing MV-MOD architectures without requiring BEV annotations would allow these developments to be used in a label-free setting.

\subsection{Label-Free and Weakly Supervised Multi-View Pedestrian Detection}

To overcome the dependency on manually annotated BEV positions, several methods have investigated 3D pedestrian localization directly from 2D detections or segmentation masks. Lima et al. (2021)~\citep{lima2021generalizable} estimate pedestrian positions on the ground plane using 2D bounding boxes and human body poses, followed by geometric association of detections across cameras. Although this approach avoids the need for manually annotated BEV positions, it relies on generating BEV pseudo-labels from 2D detections. Errors in this process, particularly due to occlusions and incomplete detections, can result in inaccurate BEV positions that are subsequently used as supervision. In contrast, our approach directly matches projected BEV predictions with 2D detections, avoiding the need to explicitly estimate BEV pseudo-labels.

More recently, learning-based approaches have been proposed to improve pedestrian localization without BEV annotations. Liu et al. \citep{liu2024unsupervised} introduce Unsupervised Multi-view Pedestrian Detection (UMPD), which uses automatically generated pedestrian masks as pseudo-labels to train a volume-based detector for pedestrian localization. Rather than relying on a learned occupancy volume, Ma et al. \citep{ma2025dchm} propose Depth-Consistent Human Modeling (DCHM), which uses Gaussian Splatting to generate multi-view consistent pseudo-depth labels for monocular depth estimation. The resulting depth maps are used to reconstruct pedestrians in a common 3D coordinate system, where cross-view segmentation matching and clustering are performed to estimate pedestrian positions.

While these methods demonstrate that pedestrian localization can be achieved without manually annotated BEV positions, they often require substantial modifications to the underlying MV-MOD architectures, limiting their applicability to existing models. 
In contrast, to these approaches we propose a weakly supervised training strategy that can be applied directly to existing BEV-based MV-MOD models. Our approach requires only minor adaptations to the prediction head, allowing existing MV-MOD architectures to be trained or pretrained without BEV annotations.
By representing BEV predictions as 3D cylinders and applying visibility-aware geometric matching across camera views, our method derives supervision directly from 2D pedestrian detections without generating intermediate BEV pseudo-labels. Furthermore, the proposed strategy allows MV-MOD networks to be pretrained on large amounts of unlabeled multi-camera video before fine-tuning with manually annotated BEV positions.

\begin{figure*}[!t]
    \centering
    \includegraphics[width=\textwidth]{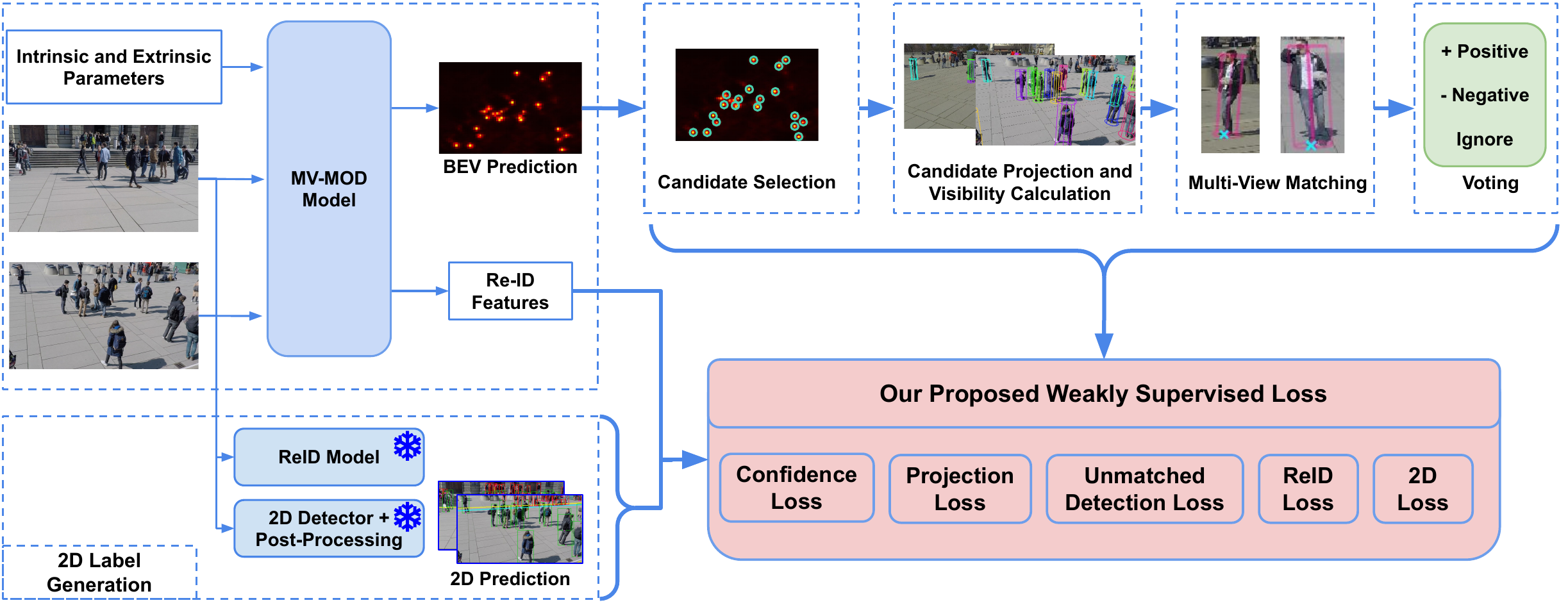}
    \caption{Overview of \ModelName. An existing MV-MOD network predicts pedestrian positions in BEV, which are represented as 3D cylinders. After selecting candidate predictions, the cylinders are projected into the camera views, where their visibility is estimated and their projections are matched with automatically generated 2D detections. Multi-view voting classifies the candidates as positive, negative, or ignored, providing supervision for the proposed weakly supervised loss functions. Additional supervision is provided through ReID and image-level detection losses.}
    \label{fig:main_method}
\end{figure*}

%% file: sec/3_method.tex
\section{\ModelName}
\label{sec:method}

\subsection{Overview}
\label{sec:overview}

The proposed method aims to train existing multi-view pedestrian detection models without manually annotated BEV pedestrian positions, using automatically generated 2D detections as weak supervision.
Since the datasets define a limited annotated area on the ground plane, pedestrians outside this region should not contribute to training. We therefore project the bottom centers of the 2D bounding boxes onto the ground plane and discard detections falling outside this area.

Given multiple synchronized cameras including there intrinsic and extrinsic parameters, the MV-MOD model predicts pedestrians as 3D cylinders in BEV, defined by their bottom center positions, heights, radii and offsets, which are projected into the individual camera views. These projections are matched with 2D detections using a visibility-aware geometric matching procedure that accounts for occlusions and missing observations. Based on the geometric evidence collected across camera views, each cylinder hypothesis is classified as positive, negative, or ignore, where ignored hypotheses are excluded from supervision. The resulting associations provide supervision for the BEV predictions through geometric and confidence losses, while additional regularization terms reduce overlapping predictions and encourage cross-view consistency, figure\ref{fig:main_method}.

\subsection{Cylinder-Based Pedestrian Representation}
\label{sec:cylinder_representation}

Let $\mathcal{I}_t=\{I_t^1,\ldots,I_t^{N_{\mathrm{cam}}}\}$ denote the images captured by $N_{\mathrm{cam}}$ synchronized and calibrated cameras at timestamp $t$. MV-MOD models commonly predict a BEV occupancy map containing $Q$ grid cells, where each cell $i$ is associated with a pedestrian confidence score $c_i\in[0,1]$, indicating the likelihood of pedestrian presence at the corresponding BEV location. We extend these predictions with a two-dimensional sub-cell offset $\Delta_i$, pedestrian height $h_i$, and radius $r_i$, resulting in a cylinder hypothesis $\mathcal{C}_i$ defined as
\begin{equation}
    \mathcal{C}_i=(c_i,\Delta_i,h_i,r_i).
\end{equation}
The cylinder position is determined by the corresponding BEV grid-cell center and the predicted sub-cell offset, while its vertical axis is perpendicular to the ground plane. This representation provides a simplified 3D approximation of pedestrians, allowing the BEV predictions to be easily related to the 2D detections from individual cameras.

\textbf{Candidate Selection.}
To limit occlusions caused by low-confidence predictions, only the $P_{\mathrm{top}}$ highest-confidence cylinder hypotheses are retained for subsequent processing. We call $\mathcal{J}_t$ the set of their corresponding BEV grid-cell indices.

\subsection{Projection and Visibility Estimation}
\label{sec:projection_visibility}

To associate the predicted 3D pedestrian positions with the 2D detections, each selected cylinder $\mathcal{C}_m$, where $m\in\mathcal{J}_t$, is projected into camera $k$, with $k\in\{1,\ldots,N_{\mathrm{cam}}\}$, using the corresponding intrinsic and extrinsic parameters.
The projected cylinder is then enclosed by a 2D axis-aligned bounding box (AABB) $B_m^k$, which is compared with the detected pedestrian bounding boxes, while $d_m^k$ denotes the distance between image plane and the cylinder.

Since multiple cylinders may overlap in an image, we estimate their visibility inspired by depth-based alpha compositing, following the classical formulation of \citet{porter1984_alphablending} and its application in 3D Gaussian Splatting \citep{gaussian_splating}. Unlike Gaussian Splatting, however,  where partially transparent primitives contribute to the rendered image, pedestrians are assumed to be opaque. Since it is initially unknown which candidate cylinders correspond to actual pedestrians, directly treating all cylinders as opaque could incorrectly occlude valid candidates and prevent them from receiving supervision. We therefore use alpha compositing to estimate visibility and subsequently apply a binary visibility decision to determine which cylinders receive supervision in each camera.

Let $\alpha_m^k(p)\in[0,1]$ denote the opacity of cylinder $\mathcal{C}_m$ at image pixel $p$ in camera $k$, estimated using a 2D Gaussian centered on the projected bounding box, with its standard deviations along the horizontal and vertical axes determined by the box width and height, respectively. The transmittance reaching cylinder $\mathcal{C}_m$ is then defined as
\begin{equation}
    T_m^k(p)=
    \prod_{\substack{n=1 \\ d_n^k<d_m^k}}^{K}
    \left(1-\alpha_n^k(p)\right).
\end{equation}
where $n$ indexes the other selected cylinders located closer to camera $k$ based on $d_m^k$. The visibility of cylinder $\mathcal{C}_m$ is then calculated as
\begin{equation}
    v_m^k=
    \frac{\sum_p\alpha_m^k(p)T_m^k(p)}
    {\sum_p\alpha_m^k(p)+\epsilon},
\end{equation}
where the sums are taken over image pixels $p$ within the projected bounding box $B_m^k$ of cylinder $\mathcal{C}_m$, and $\epsilon>0$ is a small constant introduced to ensure numerical stability. The resulting visibility $v_m^k\in[0,1]$ represents the fraction of the cylinder projection that remains visible after accounting for occlusions.

During early training, many incorrect cylinder predictions may occlude valid pedestrian hypotheses, resulting in low visibility estimates even for correctly predicted cylinders. Therefore, cylinders with low visibility should still be considered for geometric matching at this stage. As training progresses, the predictions become more accurate and incorrect occlusions decrease, allowing a higher visibility threshold to be applied. We therefore gradually increase the visibility threshold $\tau_{\mathrm{vis}}$ during training, excluding cylinders with $v_m^k < \tau_{\mathrm{vis}}$ from geometric matching in the corresponding camera view.
We initialize the visibility threshold at $\tau_{\mathrm{vis},0}=0.05$.
To adapt the visibility threshold, we use cylinders whose projections overlap with at least one 2D detection (IoU $>0$) in at least two camera views as references. Their mean visibility $v_{\mathrm{raw}}$ is used to update the threshold through an exponential moving average:
\begin{equation}
    \tau_{\mathrm{vis},s+1} =
    \beta_{\mathrm{vis}}\tau_{\mathrm{vis},s}
    +(1-\beta_{\mathrm{vis}})v_{\mathrm{raw}}.
\end{equation}
where $s$ denotes the training iteration and $\beta_{\mathrm{vis}}$ is the smoothing factor.
If no reference cylinders are found, the threshold remains unchanged. Cylinder projections with visibility below this threshold are excluded from matching, as they are considered insufficiently visible in the corresponding camera view.
The resulting set of selected cylinder hypotheses is denoted by $\mathcal{C}^v$. Their projections into camera $k$ form the set of bounding boxes $\mathcal{B}^{v,k}$.

\subsection{Multi-View Matching and Voting}
\label{sec:matching_voting}

The retained cylinder projections $\mathcal{B}^{v,k}$ are matched with the automatically generated 2D pedestrian detections independently in each camera. For each projected bounding box $B_m^k \in \mathcal{B}^{v,k}$ and detection $D_j^k$, we calculate their Generalized Intersection over Union (GIoU) \cite{GIoU}. We use $1-\mathrm{GIoU}(B_m^k,D_j^
k)$ as the assignment cost and perform matching using the Hungarian algorithm, accepting assignments with $\mathrm{GIoU}\geq0.05$.

During training, multiple cylinder hypotheses may correspond to the same pedestrian. Inspired by the one-to-many matching strategy of Phan et al. \citep{phan2026mvdgc}, we perform three rounds of Hungarian matching to associate multiple cylinder hypotheses with the same 2D detection. The Hungarian algorithm considers competing associations globally, distributing matches across different detections rather than assigning each cylinder independently to its most similar detection. Within each round, one-to-one matching ensures that each detection is assigned to at most one cylinder. After each round, the assigned cylinders are removed, while the 2D detections remain available for subsequent rounds. This allows multiple plausible cylinder hypotheses to receive geometric supervision from the same detection. The resulting cylinder hypotheses are then evaluated using their matching scores across all camera views to determine whether they represent valid pedestrians.

For each cylinder, the matched observations provide geometric evidence, while visible but unmatched projections contribute negative evidence:
\begin{equation}
q_i^k=
\begin{cases}
\mathrm{GIoU}(B_i^k,D_j^k), & \text{if matched},\\
-1, & \text{if visible but unmatched}.
\end{cases}
\end{equation}

The evidence is aggregated per cylinder across cameras using a visibility-weighted mean:

\begin{equation}
    S_i=
    \frac{\sum_k v_i^k q_i^k}
    {\sum_k v_i^k+\epsilon}.
\end{equation}

Based on this score, each cylinder is classified as positive, negative, or ignore:

\begin{equation}
y_i=
\begin{cases}
\mathrm{positive}, & S_i\geq\tau_+,\\
\mathrm{negative}, & S_i\leq\tau_-,\\
\mathrm{ignore}, & \text{otherwise}.
\end{cases}
\end{equation}

The voting thresholds are initialized with $\tau_+=0.5$ and $\tau_-=-0.5$ and adapted during training using exponential moving averages of the mean positive ($S_m>0$) and negative ($S_m<0$) cylinder consistency scores, respectively. Hypotheses with consistency scores between these thresholds ($\tau_-<S_m<\tau_+$) are ignored in the optimization to avoid introducing uncertain supervision.

To account for heavy occlusions, where pedestrians may be visible in only a single camera, we additionally classify a cylinder as positive if it achieves a GIoU of at least $0.9$ with a matched detection in any camera view, regardless of its aggregated consistency score.


\subsection{Weakly Supervised Training Objective}
\label{sec:weak_loss}

The training objective combines confidence supervision, geometric consistency, and regularization terms derived from the 2D detections and their associations with the projected cylinders.

\textbf{Confidence Loss.}
The confidence values of positive and negative cylinder hypotheses are supervised by
\begin{equation}
\begin{aligned}
\mathcal{L}_{pos}
&=-\frac{1}{|\mathcal{P}|}
\sum_{i\in\mathcal{P}}\log(c_i),\\
\mathcal{L}_{neg}
&=-\frac{1}{|\mathcal{N}|}
\sum_{i\in\mathcal{N}}\log(1-c_i).
\end{aligned}
\end{equation}
where $|\mathcal{P}|$ and $|\mathcal{N}|$ denote the numbers of positive and negative cylinder hypotheses, respectively.

\textbf{Projection Loss.}
For positive cylinder hypotheses, we minimize the geometric difference between their projected bounding boxes and the corresponding 2D detections using a combination of GIoU and Smooth-L1 loss, following Phan et al. \citep{phan2026mvdgc}. GIoU optimizes the overall bounding-box alignment, while Smooth-L1 provides additional coordinate-level supervision:

\begin{equation}
\begin{aligned}
\ell_{\mathrm{proj}}^{m,j,c}
&=1-\mathrm{GIoU}(B_m^c,D_j^c)\\
&\quad+\lambda_{L1}
\mathrm{SmoothL1}(B_m^c,D_j^c).
\end{aligned}
\end{equation}

To reduce the contribution of occlusions, the projection loss is weighted by visibility and averaged over the matched cylinders in each camera:

\begin{equation}
\mathcal{L}_{\mathrm{proj}}=
\frac{1}{|\mathcal{V}^{+}|}
\sum_{c\in\mathcal{V}^{+}}
\frac{1}{|\mathcal{M}_c^{+}|}
\sum_{(m,j)\in\mathcal{M}_c^{+}}
v_m^c\ell_{\mathrm{proj}}^{m,j,c},
\end{equation}

where $|\mathcal{M}_c^{+}|$ is the number of accepted matches associated with positive cylinders in camera $c$, and $|\mathcal{V}^{+}|$ denotes the number of cameras containing at least one such match. When no positive matches are available, the projection loss is set to zero.

\textbf{Unmatched Detection Loss.}
Some 2D detections may remain unmatched because the current BEV predictions do not provide corresponding cylinder hypotheses. To encourage the recovery of these pedestrians, we introduce a loss based on the geometric agreement between unmatched detections and the available cylinders:
\begin{equation}
\mathcal{L}_{FN}=
-\frac{1}{|\mathcal{U}|}
\sum_{(j,c)\in\mathcal{U}}
\log\left(
\max_i
c_i\frac{\mathrm{GIoU}(B_i^c,D_j^c)+1}{2}
+\epsilon
\right),
\end{equation}

where $|\mathcal{U}|$ denotes the number of unmatched 2D detections. This loss encourages the model to increase the confidence and geometric agreement of hypotheses that can explain missing observations.




\textbf{Cross-View Appearance Consistency.}
Geometric matching alone may be ambiguous in crowded scenes, where multiple pedestrians have overlapping projections. To address this issue we introduce a ReID loss that uses appearance relationships between automatically generated 2D detections to supervise both 2D appearance embeddings and predicted BEV cylinders.

A pretrained ReID model extracts appearance embeddings from the 2D detections. Their cosine similarities are used for Hungarian matching between camera views, with assignments exceeding a similarity threshold of 0.8 considered positive ReID pairs. Distinct detections within the same camera are considered negative pairs, while all remaining pairs are ignored to avoid uncertain identity supervision.

These relationships are transferred to the BEV cylinders using the geometric matches from Section \ref{sec:matching_voting}. Cylinders associated with detections forming positive ReID pairs are treated as positive pairs, while cylinders matched to different detections in the same camera are treated as negative pairs. Contradictory relationships are ignored. When both detections of a positive ReID pair match the same cylinder, its BEV embedding is also encouraged to be similar to their 2D embeddings.

We apply supervised contrastive learning \citep{khosla2020_SupCon_loss} to these relationships, encouraging similar embeddings for positive pairs and dissimilar embeddings for negative pairs. This yields a 2D ReID loss $\mathcal{L}_{\mathrm{2D}}^{\mathrm{ReID}}$ and a BEV ReID loss $\mathcal{L}_{\mathrm{BEV}}^{\mathrm{ReID}}$, which also incorporates BEV–2D appearance consistency. The combined loss is
$$
\mathcal{L}_{\mathrm{ReID}} =
\mathcal{L}_{\mathrm{2D}}^{\mathrm{ReID}}
+
\lambda_{\mathrm{BEV}}\mathcal{L}_{\mathrm{BEV}}^{\mathrm{ReID}},
$$
with $\lambda_{\mathrm{BEV}}$ being a weighting factor.

\textbf{2D Detection Loss.}

The image prediction branch is additionally supervised using the automatically generated 2D detections. Following standard 2D detection approaches, we use a focal loss for pedestrian center predictions and an L1 loss for offsets and bounding-box dimensions:

\begin{equation}
\mathcal{L}_{2D} =
\frac{1}{C}\left(\mathcal{L}_{\mathrm{focal}}
+\lambda_{\mathrm{off}}\mathcal{L}_{\mathrm{off}}
+\frac{\lambda_{\mathrm{size}}}{10}\mathcal{L}_{\mathrm{size}}
\right),
\end{equation}

where $\lambda_{\mathrm{off}}$, and $\lambda_{\mathrm{size}}$ control the contributions of the individual loss terms. The offset and size losses are calculated only at valid pedestrian detections.

The complete training objective is
\begin{equation}
\begin{aligned}
\mathcal{L}_{weak}
&=\mathcal{L}_{pos}+\lambda_{neg}\mathcal{L}_{neg} +\lambda_{proj}\mathcal{L}_{proj}+\\
&\quad\lambda_{FN}\mathcal{L}_{FN}+
\lambda_{ReID}\mathcal{L}_{ReID}
+\lambda_{2D}\mathcal{L}_{2D}.
\end{aligned}
\end{equation}

\subsection{Inference and Supervised Fine-Tuning}
\label{sec:inference}

\input{results_tabels/main_results}

The proposed training strategy does not modify the inference procedure of the underlying MV-MOD model. During inference, the network predicts pedestrian positions directly in BEV using the synchronized camera images, without requiring the external 2D detector, cylinder projection, or multi-view matching procedures.
Additionally, the weights learned from unlabeled multi-camera videos can be used to initialize a supervised MV-MOD model, which is subsequently fine-tuned using manually annotated BEV positions.

%% file: results_tabels/main_results.tex
\begin{table*}[t]
\centering
\small
\setlength{\tabcolsep}{6pt}

\begin{tabular*}{\textwidth}{@{\extracolsep{\fill}}lcccccccc@{}}
\toprule

\multirow{2}{*}{Method}
& \multicolumn{4}{c}{WildTrack}
& \multicolumn{4}{c}{MultiviewX} \\

\cmidrule(lr){2-5}
\cmidrule(lr){6-9}

& MODA & MODP & Prec. & Recall
& MODA & MODP & Prec. & Recall \\

\midrule

RCNN \& Clustering~\cite{xu2016multiview}
& 11.3 & 18.4 & 68.0 & 43.0
& 18.7 & 46.4 & 63.5 & 43.9 \\

POM-CNN~\cite{lopez2022semantic}
& 23.2 & 30.5 & 75.0 & 55.0
& -- & -- & -- & -- \\

Pre-DeepMCD~\cite{zhu2019multicamera}
& 33.4 & 52.8 & 93.0 & 36.0
& -- & -- & -- & -- \\

BP \& BB + CC~\cite{lima2021generalizable}
& 56.9 & 67.3 & 80.8 & 74.6
& -- & -- & -- & -- \\

UMPD~\cite{liu2024unsupervised}
& 76.6 & 61.2 & 90.1 & 86.0
& 67.5 & 79.4 & 93.4 & 72.6 \\

DCHM~\cite{ma2025dchm}
& 84.2 & 80.3 & 90.2 & 84.6
& 78.4 & \textbf{82.3} & 90.7 & \textbf{86.9} \\

\midrule

Ours (Beyond-Centers~\cite{beyond_centers})
& \textbf{84.8} & \textbf{82.1} & \textbf{92.3} & \textbf{92.4}
& \textbf{81.6} & \textbf{82.3} & 95.4 & 85.7 \\

Ours (EarlyBird~\cite{teepe2023earlybird})
& 82.0 & 78.1 & 90.3 & 91.9
& 79.1 & 72.9 & \textbf{97.6} & 81.1 \\


\bottomrule
\end{tabular*}

\caption{Comparison of unsupervised and weakly supervised multi-view pedestrian detection methods
on WildTrack and MultiviewX. Results for existing methods
are reported by \cite{ma2025dchm}. All metrics are given in \%. Higher value denote better results for all metrics.}

\label{tab:sota_comparison}
\end{table*}

%% file: sec/4_experiments.tex
\section{Experiments}
\subsection{Experimental Setup}


We evaluate our proposed weakly supervised training strategy on two different MV-MOD architectures: Beyond-Centers \citep{beyond_centers} and EarlyBird \citep{teepe2023earlybird}. We compare their performance with existing unsupervised and weakly supervised MV-MOD methods, including RCNN \& Clustering \citep{xu2016multiview}, POM-CNN \citep{lopez2022semantic}, Pre-DeepMCD \citep{zhu2019multicamera}, BP \& BB + CC \citep{lima2021generalizable}, UMPD \citep{liu2024unsupervised}, and DCHM \citep{ma2025dchm}, on the WildTrack \citep{chavdarova2017wildtrack} and MultiviewX \citep{hou2020multiview_MVDet} datasets.

Next, we investigate the effectiveness of our method as a pretraining strategy by comparing supervised fine-tuning after weakly supervised pretraining with fully supervised training from scratch.
We further assess annotation efficiency by evaluating performance with 100\%, 10\%, and 0\% of the annotated BEV training data, where 0\% corresponds to evaluation without supervised fine-tuning.


\subsection{Datasets and Metrics}

\textbf{MultiviewX} is a synthetic dataset generated using Unity, simulating crowded scenes within a  $16 \times 23$ m² area. It consists of six calibrated cameras with a resolution of $1080 \times 1920$ pixels and a frame rate of 2 fps. The standard training protocol uses the first 360 of the 400 annotated frames for training and the remaining 40 for testing.

\textbf{WildTrack} is a real-world dataset covering an area of $12 \times 36$ m². It contains recordings from seven synchronized cameras at a resolution of $1080 \times 1920$ pixels and a frame rate of 60 fps, with 400 annotated frames sampled at 2 fps. The standard training protocol uses 360 of the 400 annotated frames for training and the remaining 40 for testing. Following DCHM, we instead extend the training set to all 4200 frames per camera without using manual annotations, while retaining the same 40 annotated frames for testing.

\textbf{Detection Metrics.}
We evaluate detection performance using the standard multi-view detection metrics introduced by \citet{chavdarova2017wildtrack}. Predictions are matched to ground-truth pedestrian positions in BEV using a Euclidean distance threshold of 0.5 m. We report Multiple Object Detection Accuracy (MODA), defined as $\mathrm{MODA}=1-(FP+FN)/GT$, where $FP$, $FN$, and $GT$ denote false positives, false negatives, and the number of ground-truth pedestrians, respectively. Multiple Object Detection Precision (MODP) measures localization accuracy as $\mathrm{MODP}=\frac{1}{TP}\sum_{i=1}^{TP}(1-d_i/0.5)$, where $d_i$ is the distance between a matched prediction and its ground truth. Additionally, we report precision and recall.

\subsection{Implementation Details}
We follow the original training protocol of each underlying MV-MOD model, retaining its network architecture, image preprocessing, data augmentation, optimizer, and learning rate schedule. We replace only the original supervised loss functions with our proposed weakly supervised loss functions.

%% file: sec/5_results.tex
\section{Results}

Table \ref{tab:sota_comparison} compares our approach with existing BEV-annotation-free MV-MOD methods on WildTrack and MultiviewX. On WildTrack, our method achieves a new state-of-the-art with 84.8\% MODA using Beyond-Centers. Additionally, our approach achieves 82.0\% MODA using EarlyBird, demonstrating its applicability to different MV-MOD models. On MultiviewX, our approach achieves 81.6\% MODA using Beyond-Centers, surpassing DCHM by 3.2 percentage points. Our method also achieves the highest MODP and recall on WildTrack, using Beyond-Centers model, as well as the highest precision on MultiviewX. These results demonstrate that our weakly supervised training strategy achieves state-of-the-art performance among methods trained without BEV annotations on both datasets and can be applied to different MV-MOD architectures with only minor modifications.

\begin{figure}[t]
  \centering
   \includegraphics[width=0.95\linewidth]{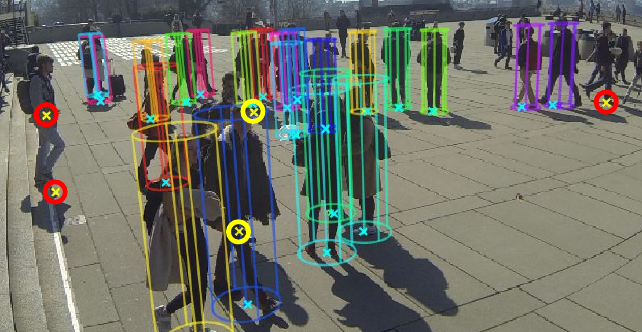}

   \caption{Qualitative results on WildTrack. Our method successfully detects pedestrians in crowded scenes with high density and partial occlusions. Missed detections are highlighted by red circles near the boundaries of the annotated area and yellow circles in regions of severe occlusion.}
   \label{fig:limitation}
\end{figure}

The qualitative results in Fig. \ref{fig:limitation} further illustrate the capabilities and remaining challenges of our approach. The model successfully detects pedestrians in crowded scenes with high pedestrian density and partial occlusions. However, missed detections occur under severe occlusions and near the boundaries of the annotated area. In the latter case, inaccuracies in the estimated foot positions of pedestrians in the automatically generated 2D pseudo-labels can lead to incorrect inclusion or exclusion of detections during pseudo-label filtering, reducing detection performance near these boundaries.

Beyond training without BEV annotations, we evaluate whether the learned representations provide a useful initialization for supervised fine-tuning. Table \ref{tab:pretraining} presents the results using different amounts of BEV annotations on WildTrack. Beyond-Centers achieves 84.8\% MODA without fine-tuning, increasing to 89.8\% with only 10\% of the annotations and 91.2\% with all annotations, slightly surpassing fully supervised training from scratch (91.0\%). Similarly, EarlyBird achieves 82.0\%, 89.3\%, and 91.9\% MODA, respectively, compared to 91.2\% when trained from scratch. These results demonstrate that our weakly supervised pretraining strategy enables both models to achieve performance close to fully supervised training while requiring only a small fraction of the BEV annotations.

\input{results_tabels/small_data_finetune}

\subsection{Limitations}
Although our weakly supervised training strategy achieves competitive detection performance, it remains subject to limitations arising from the geometric approximations used to establish supervision.  First, representing pedestrians as rigid cylinders cannot fully capture variations in body shape and pose. This can produce inaccurate 2D projections and reduce matching scores, potentially excluding valid cylinder hypotheses from supervision. Second, our visibility estimation relies on alpha compositing, which provides only an approximation of pedestrian occlusion. Since pedestrians are opaque and their 2D bounding boxes may contain background regions or other pedestrians, the resulting visibility estimates can be inaccurate, potentially suppressing valid supervision for partially occluded pedestrians.

\section{Conclusion}

In this work, we introduced \ModelName\ a weakly supervised training strategy for multi-view pedestrian detection. By representing pedestrians as 3D cylinders and using multi-view geometric and ReID appearance consistency to generate supervision from 2D detections, our approach can be applied to existing MV-MOD architectures with only minor modifications.

Our method achieves state-of-the-art performance among methods trained without BEV annotations on both WildTrack and MultiviewX, reaching 84.8\% and 81.6\% MODA, respectively. Furthermore, we demonstrated the effectiveness of our approach for pretraining, with subsequent fine-tuning on only 10\% of the annotated data achieving performance close to fully supervised training. These results highlight the potential of weakly supervised learning to reduce the annotation requirements of multi-view pedestrian detection.




%% file: results_tabels/small_data_finetune.tex
\begin{table}[h]
\centering
\footnotesize
\setlength{\tabcolsep}{4pt}

\begin{tabular}{@{}llcccc@{}}
\toprule
Model & Training & MODA & MODP & Prec. & Recall \\
\midrule

\multicolumn{6}{c}{\textbf{WildTrack}} \\
\midrule

\multirow{3}{*}{Beyond-Centers}
& Scratch~\cite{beyond_centers} & 91.0 & 82.6 & 94.3 & 96.9 \\
& 100\%   & 91.2 & 83.9 & 93.9 & 97.5 \\
& 10\%    & 89.8 & 83.2 & 94.3 & 95.6 \\
& 0\%    & 84.8 & 82.1 & 92.3 & 92.4 \\

\addlinespace
\multirow{3}{*}{EarlyBird}
& Scratch~\cite{teepe2023earlybird} & 91.2 & 81.8 & 94.9 & 96.3 \\
& 100\%   & 91.9 & 83.1 & 95.9 & 96.0 \\
& 10\%    & 89.3 & 81.5 & 95.2 & 94.0 \\
& 0\%    & 82.0 & 78.1 & 90.3 & 91.9 \\

\bottomrule
\end{tabular}

\caption{
Comparison of supervised training from scratch and fine-tuning after weakly supervised pretraining on WildTrack, using 100\%, 10\%, or 0\% annotated training data, where 0\% corresponds to evaluation without supervised fine-tuning. All metrics are reported in \%.
}

\label{tab:pretraining}
\end{table}

%% file: sec/X_suppl.tex
\clearpage
\setcounter{page}{1}
\maketitlesupplementary

\section{2D Label Generation}
\label{sec:2D_label_generation}

To generate weak supervision, we apply a pretrained and frozen pedestrian detector to each image, namly SAM2~\cite{ravi2025sam2}. Since the evaluation is restricted to a predefined annotated area, according to the evluation protocol of the datasets Wildtrack\cite{chavdarova2017wildtrack} and MultiviewX\cite{hou2020multiview_MVDet}, detections outside this region must be excluded to avoid predictions considered as false positives according to the evaluation protocol. For each detected pedestrian, we project there foot positions, i.e., the bottom center of its 2D bounding box, onto the ground plane using the camera intrinsic and extrinsic parameters and retain only detections whose projected positions fall within the specified annotated area.

\begin{figure}[t]
  \centering
   \includegraphics[width=0.9\linewidth]{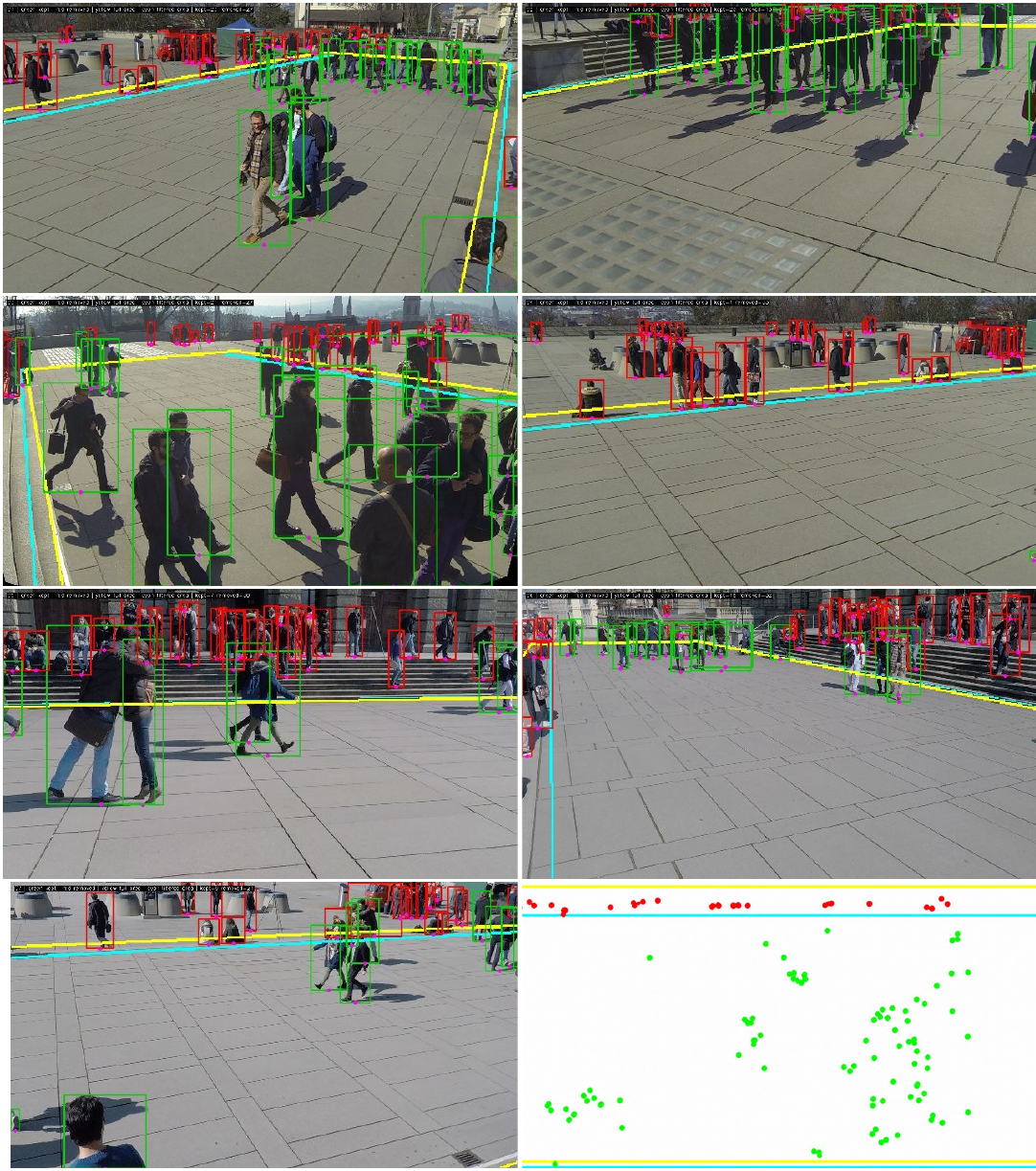}
   \caption{Spatial filtering of automatically generated 2D pedestrian detections on WildTrack. Green bounding boxes indicate retained detections, while red boxes indicate excluded detections. Yellow lines mark the original annotated area boundaries, while cyan lines indicate the adjusted filtering boundaries. The upper boundary is shifted inward to exclude pedestrians sitting on the stairs, while the lower boundary is extended outward to account for inaccuracies in estimated foot positions. Where the yellow and cyan lines nearly overlap, they appear as a single green line. The bottom-right panel shows the corresponding pedestrian positions projected into the BEV.}
   \label{fig:2D_filter}
\end{figure}

To reduce incorrect detections near the annotation boundaries, we introduce different margins for the upper and lower boundaries of the annotated area. The upper boundary is shifted inward to exclude pedestrians sitting on the stairs, while the lower boundary is extended outward to retain pedestrians whose estimated foot positions fall slightly outside the annotated area. The resulting filtering is illustrated in Fig.~\ref{fig:2D_filter}.

\section{Visualisation of Cylinder Limitations}
\begin{figure}[t]
  \centering
   \includegraphics[width=0.9\linewidth]{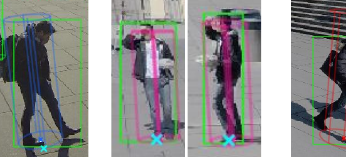}

   \caption{Limitations of cylinder representations under varying poses and occlusions. Left: A non-upright pedestrian cannot be accurately approximated by a cylinder. Middle: A cylinder may fit a pedestrian in one view but not another. Right: Partial occlusion produces a distorted 2D bounding box that differs from the cylinder projection. Colored wireframes show projected cylinders, green boxes indicate 2D detections, and cyan crosses mark GT pedestrian positions on the ground plane.}
   \label{fig:cylinder_limitations}
\end{figure}

Figure~\ref{fig:cylinder_limitations} illustrates limitations of our cylinder-based pedestrian representation. These arise primarily from variations in body shape and pose, viewpoint-dependent silhouettes, and partial occlusions that alter the visible extent of pedestrians. Consequently, projected cylinder bounding boxes may differ from the corresponding 2D detections, potentially affecting the matching process and resulting weak supervision.

\section{Quality of Generated Supervision}

To evaluate the quality of the generated supervision, we investigate whether positively labeled cylinders are supported by 2D detections corresponding to the same pedestrian across camera views. Since the automatically generated 2D detections do not provide ground-truth pedestrian identities, we use the ground-truth annotations of WildTrack for this analysis. Specifically, we replace the automatically generated detections with ground-truth 2D bounding boxes during matching and voting to obtain a 3D ground-truth. Their associated pedestrian identities are used exclusively to evaluate cross-view consistency and do not influence the voting decisions. Unlike the geometric consistency measure used for voting in Sec.\ref{sec:matching_voting}, identity consistency evaluates whether matched detections correspond to the same pedestrian across camera views. We evaluate model checkpoints at epochs 0, 5, 10, and 15 to investigate how the quality of the generated supervision evolves during training.

\paragraph{Quality of Voting Assignments.}
We first evaluate the spatial correctness of the positive, negative, and ignored cylinder assignments by comparing their predicted BEV positions with the ground-truth pedestrian positions. A cylinder is considered GT positive if its distance to the nearest ground-truth pedestrian is below 0.5\,m, and GT negative otherwise. As shown in Table~\ref{tab:supp_spatial}, positively labeled cylinders exhibit consistently high spatial accuracy, with more than 99.5\% located within 0.5\,m of a ground-truth pedestrian across all evaluated checkpoints. Furthermore, the proportion of positive assignments increases from 55.3\% at epoch 0 to 75.9\% at epoch 15, while the proportion of ignored cylinders decreases from 39.6\% to 19.1\%. These results indicate that an increasing proportion of candidate cylinders receives positive supervision during training, while maintaining high spatial accuracy. The percentages in Table~\ref{tab:supp_spatial} represent the fraction of cylinders assigned a given voting label that are GT positive or GT negative at each epoch.
\begin{table}[h]
    \centering
    \scriptsize
    \setlength{\tabcolsep}{3pt}
    \begin{tabular}{@{}ccrrrr@{}}
        \toprule
        Vote & GT & Epoch 0 & Epoch 5 & Epoch 10 & Epoch 15 \\
        \midrule
        \multirow{2}{*}{P}
        & Positive & 99.5\% (1233) & 99.8\% (1578) & 99.9\% (1504) & 99.9\% (1457) \\
        & Negative & 0.5\% (6) & 0.2\% (3) & 0.1\% (2) & 0.1\% (1) \\
        \midrule
        \multirow{2}{*}{N}
        & Positive & 8.0\% (9) & 11.1\% (14) & 17.2\% (23) & 13.7\% (13) \\
        & Negative & 92.0\% (104) & 88.9\% (112) & 82.8\% (111) & 86.3\% (82) \\
        \midrule
        \multirow{2}{*}{I}
        & Positive & 91.1\% (809) & 95.1\% (469) & 94.8\% (455) & 93.5\% (343) \\
        & Negative & 8.9\% (79) & 4.9\% (24) & 5.2\% (25) & 6.5\% (24) \\
        \bottomrule
    \end{tabular}
    \caption{Spatial agreement of voting labels (P/N/I) with GT pedestrian positions. Percentages and absolute counts are reported.}
    \label{tab:supp_spatial}
\end{table}

\paragraph{Cross-View Identity Consistency.}
Although positively labeled cylinders exhibit high spatial accuracy, proximity to a ground-truth pedestrian does not necessarily imply that the associated 2D bounding boxes correspond to the same person across camera views. We therefore use the ground-truth pedestrian identities to evaluate the consistency of the cylinder-to-detection associations. A cylinder is considered identity-consistent if all matched camera views correspond to the same pedestrian, requiring at least two matched views. As shown in Table~\ref{tab:supp_identity}, the proportion of identity-consistent positive cylinders increases from 53.7\% at epoch 0 to 75.4\% at epoch 15. This indicates that the cross-view associations become more consistent during training. Nevertheless, a fraction of positively labeled cylinders remains associated with different pedestrians across camera views, despite their high spatial accuracy. Ignored cylinders exhibit lower identity consistency than positively labeled cylinders, suggesting more ambiguous cross-view associations. In contrast, most negative cylinders have fewer than two matched camera views, indicating limited multi-view support for these hypotheses.
\begin{table}[h]
    \centering
    \scriptsize
    \setlength{\tabcolsep}{3pt}
    \begin{tabular}{@{}clrrrr@{}}
        \toprule
        Label & GT & Epoch 0 & Epoch 5 & Epoch 10 & Epoch 15 \\
        \midrule
        \multirow{3}{*}{P}
        & Consistent & 53.7\% (665) & 73.6\% (1163) & 72.6\% (1093) & 75.4\% (1099) \\
        & Inconsistent & 46.3\% (574) & 26.4\% (418) & 27.4\% (413) & 24.6\% (359) \\
        & Excluded & 0 & 0 & 0 & 0 \\
        \midrule
        \multirow{3}{*}{N}
        & Consistent & 0.0\% (0) & 25.0\% (2) & 57.1\% (4) & 0.0\% (0) \\
        & Inconsistent & 100.0\% (2) & 75.0\% (6) & 42.9\% (3) & 100.0\% (9) \\
        & Excluded & 111 & 118 & 127 & 86 \\
        \midrule
        \multirow{3}{*}{I}
        & Consistent & 32.4\% (277) & 45.3\% (219) & 44.1\% (207) & 47.2\% (170) \\
        & Inconsistent & 67.6\% (579) & 54.7\% (264) & 55.9\% (262) & 52.8\% (190) \\
        & Excluded & 32 & 10 & 11 & 7 \\
        \bottomrule
    \end{tabular}
    \caption{Cross-view identity consistency of voting labels (P/N/I). All matched cameras must agree on the GT identity. Fewer than two matches are excluded.}
    \label{tab:supp_identity}
\end{table}

\paragraph{Relaxed Cross-View Identity Consistency.}
However, our voting strategy does not require perfect agreement across all camera views to assign positive supervision. Individual camera views may provide conflicting evidence, particularly in crowded scenes with overlapping pedestrians. To investigate the effect of such disagreements, we relax the previous consistency criterion by allowing one matched camera to disagree with the majority pedestrian identity, while requiring at least two cameras to support that identity. As shown in Table~\ref{tab:supp_identity_relaxed}, the proportion of positive cylinders satisfying this criterion increases from 79.9\% at epoch 0 to 93.2\% at epoch 15, compared with 53.7\% and 75.4\%, respectively, under strict consistency. 
Furthermore, at epoch 15, 75.6\% of ignored cylinders satisfy the relaxed consistency criterion. This lower consistency suggests that ignored hypotheses exhibit more ambiguous cross-view associations, whereas positive assignments receive stronger support from multiple camera views.
\begin{table}[h]
    \centering
    \scriptsize
    \setlength{\tabcolsep}{2.5pt}
    \begin{tabular}{@{}clrrrr@{}}
        \toprule
        Label & GT & Epoch 0 & Epoch 5 & Epoch 10 & Epoch 15 \\
        \midrule
        \multirow{3}{*}{P}
        & Consistent & 79.9\% (990) & 93.9\% (1484) & 93.1\% (1402) & 93.2\% (1359) \\
        & Inconsistent & 20.1\% (249) & 6.1\% (97) & 6.9\% (104) & 6.8\% (99) \\
        & Excluded & 0 & 0 & 0 & 0 \\
        \midrule
        \multirow{3}{*}{N}
        & Consistent & 0.0\% (0) & 25.0\% (2) & 57.1\% (4) & 0.0\% (0) \\
        & Inconsistent & 100.0\% (2) & 75.0\% (6) & 42.9\% (3) & 100.0\% (9) \\
        & Excluded & 111 & 118 & 127 & 86 \\
        \midrule
        \multirow{3}{*}{I}
        & Consistent & 64.0\% (548) & 75.6\% (365) & 77.0\% (361) & 75.6\% (272) \\
        & Inconsistent & 36.0\% (308) & 24.4\% (118) & 23.0\% (108) & 24.4\% (88) \\
        & Excluded & 32 & 10 & 11 & 7 \\
        \bottomrule
    \end{tabular}
    \caption{Relaxed cross-view identity consistency (All$-1$) for voting labels (P/N/I). At least two cameras must agree on the GT identity, with at most one disagreeing camera. Cylinders with fewer than two matches are excluded.}
    \label{tab:supp_identity_relaxed}
\end{table}

\section{Qualitative Results}
We present qualitative results of the proposed cylinder filtering process by visualizing the resulting positive (P), negative (N), and ignored (I) cylinder hypotheses in green, red, and yellow, respectively. To reduce visual clutter, only the lower circular base of each cylinder is shown. 

\begin{figure*}[t]
\centering
\includegraphics[width=0.95\linewidth]{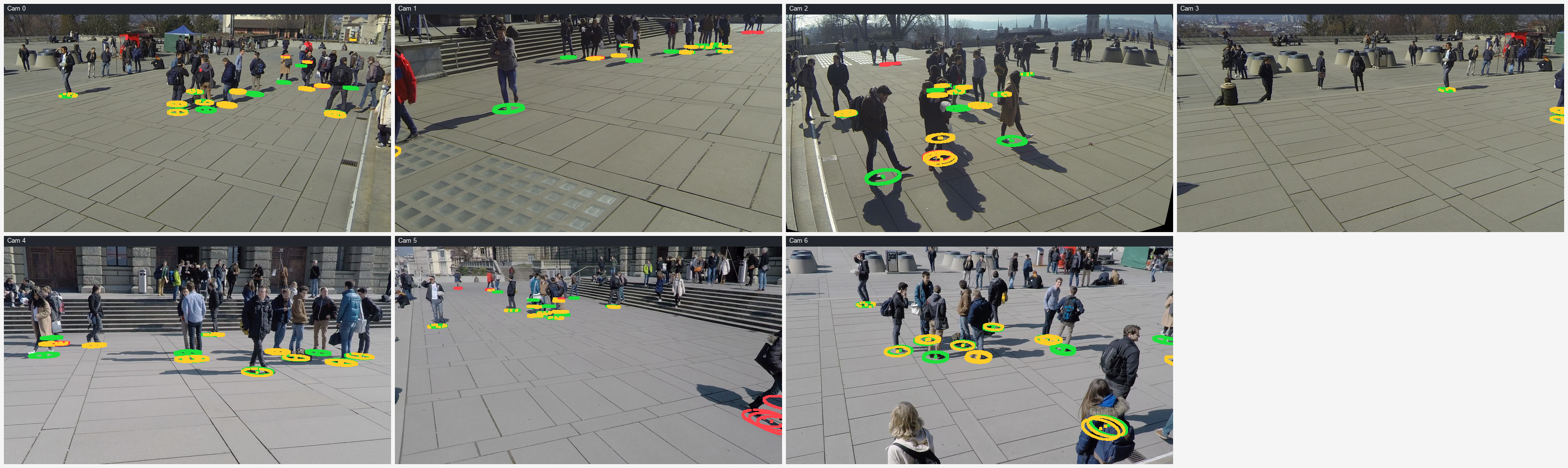}

\vspace{4mm}

\makebox[0.95\linewidth][l]{%
    \includegraphics[width=0.95\linewidth]{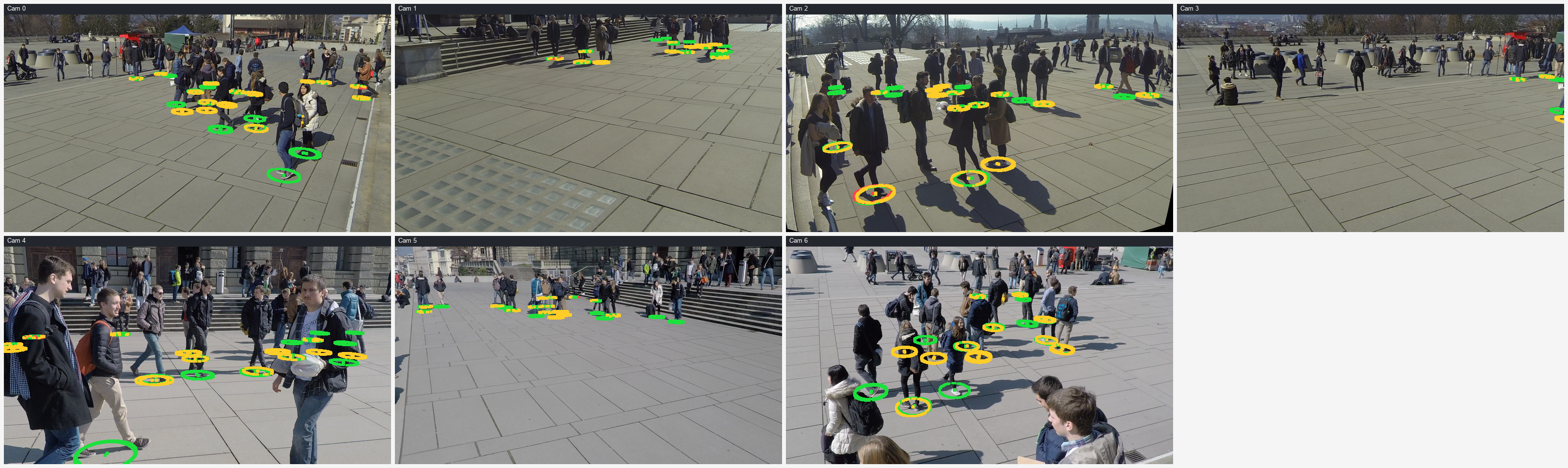}%
    \hspace*{-0.95\linewidth}%
    \begin{picture}(0,0)
        \put(255,78){\color{red}\linethickness{1.5pt}\framebox(15,40){}}
    \end{picture}%
}%

\vspace{4mm}

\includegraphics[width=0.95\linewidth]{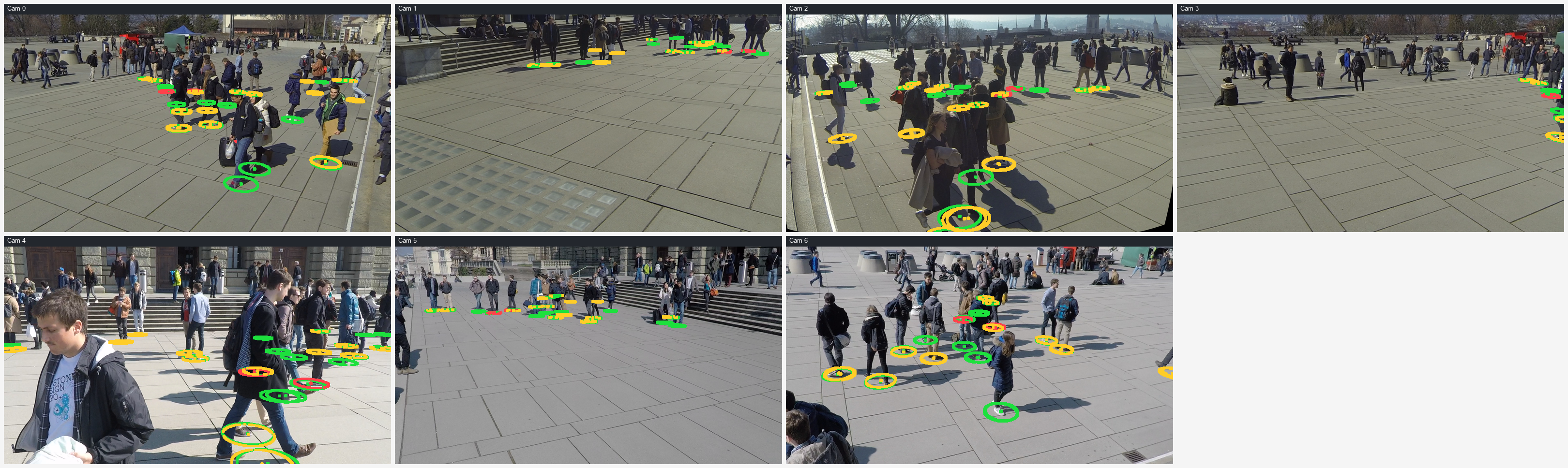}

\caption{Qualitative cylinder filtering results across seven camera views for three WildTrack scenes. Green, yellow, and red cylinder bases indicate positive, ignored, and negative supervision labels, respectively. The red bounding box in the middle example highlights a pedestrian represented by multiple spatially overlapping cylinder hypotheses with conflicting supervision labels.}
\label{fig:qualitative_voting}
\end{figure*}

As shown in Figure~\ref{fig:qualitative_voting}, positive and ignored cylinder hypotheses frequently occur in close proximity around pedestrians, while negative hypotheses are observed both near the boundaries of the annotated area and within the scene. The red bounding box highlights a limitation of the proposed filtering process, where four closely located cylinders representing the same pedestrian receive different supervision labels: one positive, one negative, and two ignored. This occurs because different camera views may favor different cylinder hypotheses during 2D matching, resulting in different voting evidence despite their nearly identical spatial locations. In this example, the negatively labeled cylinder receives an accepted match in only one camera, while neighboring hypotheses are matched in additional views. Its aggregated voting score therefore falls below the negative threshold, despite its proximity to the ground-truth pedestrian position. This illustrates how view-dependent matching can produce conflicting supervision labels for geometrically similar hypotheses.

